\documentclass[10pt,letterpaper]{article}
\usepackage{amsmath,amssymb,graphicx,booktabs,array}
\usepackage[colorlinks=true,linkcolor=black,citecolor=black,urlcolor=black]{hyperref}
\newcommand{\papertitle}{MarisSim: A Physics-Based Simulator for Coherent Forward-Looking Sonar Imaging}
\newcommand{\authors}{Meng Xiao, Wenjie Lu, Yapeng Zhou, Mingkai Huang, Wenxiao Ke, Binyu Nie, and Xiaohong Chen}
\newcommand{\authorsdisplay}{Meng Xiao, Wenjie Lu, Yapeng Zhou, Mingkai Huang,\\[2pt]Wenxiao Ke, Binyu Nie, and Xiaohong Chen}
\newcommand{\affiliations}{College of Artificial Intelligence, Harbin Institute of Technology, Shenzhen}
\hypersetup{pdftitle={\papertitle},pdfauthor={\authors},pdfsubject={Acoustic simulation of forward-looking sonar}}
\ifdefined\XeTeXversion
  \DeclareFontShape{TU}{lmr}{m}{n}{<-> "[lmroman10-regular]:mapping=tex-text;"}{}
  \DeclareFontShape{TU}{lmr}{m}{sl}{<->ssub*lmr/m/n}{}
  \DeclareFontShape{TU}{lmr}{m}{it}{<->ssub*lmr/m/n}{}
  \DeclareFontShape{TU}{lmr}{b}{n}{<-> "[lmroman10-bold]:mapping=tex-text;"}{}
  \DeclareFontShape{TU}{lmr}{bx}{n}{<-> "[lmroman10-bold]:mapping=tex-text;"}{}
\fi
\newcommand{\cmark}{\ensuremath{\bullet}}
\newcommand{\pmark}{\ensuremath{\circ}}
\newcommand{\xmark}{--}
\begin{document}
\thispagestyle{plain}
\begin{center}
\rule{\linewidth}{1.1pt}\par
\vspace{5pt}
{\LARGE\bfseries MarisSim: A Physics-Based Simulator for\\[3pt]
Coherent Forward-Looking Sonar Imaging\par}
\vspace{4pt}
\rule{\linewidth}{0.45pt}\par
\ifx\authors\empty\else
\vspace{6pt}{\large\authorsdisplay\par}\vspace{3pt}{\small\affiliations\par}
\fi
\vspace{4pt}
{\small PREPRINT \quad 30 DECEMBER 2026}
\end{center}

\begin{abstract}
\noindent Accurate simulation of high-frequency forward-looking sonar (FLS) requires modeling acoustic phase, surface scattering, and receiver response. At 2.1~MHz, a reflector displacement of just 0.179~mm can reverse the round-trip phase, causing near-complete cancellation of the received signal. Conventional robotics simulators generally discard phase information before signal summation, making it difficult to reproduce such coherent effects. We present MarisSim, an OptiX/CUDA-based simulator that models coherent acoustic propagation through rough elastic and layered boundaries, including multipath interactions and near-field array reception. Its core methods combine reciprocal energy-conserving scattering, dual-weight broadband transport, and spherical-focus beamforming. MarisSim also models major sources of sonar image degradation, including surface speckle, multipath reverberation, volume scattering from suspended particles and bubbles, and receiver noise and distortions. It provides paired clean and noisy IQ data for downstream learning. We evaluate MarisSim against 2,273 real Oculus~M1200d tank pings and four controlled 3D simulation baselines. On an RTX~3090, it achieves a single-band ping time of 6.45~ms while reproducing half-wavelength phase cancellation. Compared with the baselines, MarisSim substantially reduces texture and perceptual errors. A lightweight segmentation network trained exclusively on MarisSim data achieves 23.76\%~IoU on real sonar images, reaching 92.7\% of the performance of a model trained on real data.

\end{abstract}

\noindent\textbf{Code availability.} The MarisSim code is open source at \url{https://github.com/wusuosi/MarisSim}.
\par\smallskip

\begin{figure}[!htb]
\centering
\includegraphics[width=\linewidth]{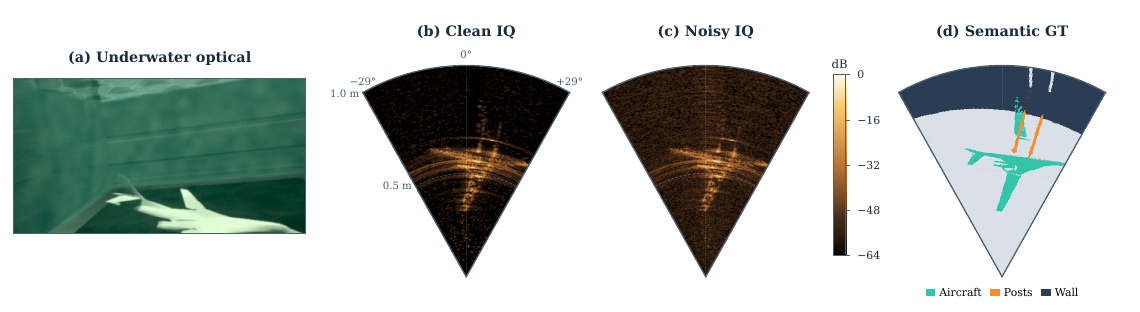}
\caption{Synchronized multimodal output from MarisSim for a submerged model aircraft at 2.1~MHz (352 range bins spanning 0--1.02~m; 256 beams spanning \(58.6^\circ\)). (a) Co-registered underwater optical render from the companion optical renderer \texttt{MarisWater}. (b) Coherent beam-IQ fan without receiver noise, exposing crisp multipath bands and oblique specular highlights. (c) Paired noisy beam-IQ fan sharing the same peak reference (\(-64\) to \(0\)~dB). (d) Aligned semantic ground truth separating aircraft, support posts, and tank wall.}\label{fig:iq}
\end{figure}

\section{Introduction}
High-frequency forward-looking sonar (FLS) plays an important role in underwater robotic perception, particularly in turbid environments where optical cameras are ineffective. However, collecting and annotating real sonar data is costly and difficult, making synthetic data an attractive resource for training and evaluating perception models. The usefulness of such data depends on how faithfully the simulator reproduces real acoustic phenomena. In particular, sonar image formation is governed not only by echo intensity but also by acoustic phase and interference, which can change significantly with even small variations in target position.

Achieving realistic coherent sonar simulation in general 3D environments remains challenging. Existing approaches often rely on intensity-based rendering~\cite{cerqueira2017,cieslak2019,potokar2022,song2025,wang2025}, while channel-level models that preserve complex signals have more limited support for general 3D scenes and multipath propagation~\cite{choi2021,blachet2017}. Addressing this gap requires a unified treatment of several related problems. Rough elastic and layered boundaries exhibit rapidly varying reflection near critical angles and resonances, making energy conservation and acoustic reciprocity difficult to maintain simultaneously. Meanwhile, coherent specular returns and random surface fluctuations require different treatments in broadband transport. These challenges extend to near-field array reception, where spherical wavefront curvature affects beamforming accuracy, particularly when multipath interference makes numerical precision critical.

We present \textbf{MarisSim} (\emph{Marine Acoustic Reciprocal Imaging Sonar Simulator}, echoing Latin \emph{maris}, ``of the sea''), an OptiX/CUDA-based simulator for coherent forward-looking sonar imaging (Figure~\ref{fig:iq}). It models complex acoustic propagation through rough elastic and layered boundaries, including multipath interactions, and synthesizes signals at a finite receiving array using near-field beamforming. Its design combines reciprocal energy-conserving scattering, dual-weight broadband transport, and deterministic GPU computation. MarisSim also models major sources of sonar image degradation, including surface speckle, multipath reverberation, volume scattering from suspended sediments and gas bubbles, and receiver-chain noise and distortions. Paired clean and noisy IQ outputs are generated from identical acoustic arrivals to support downstream learning.

The main contributions are as follows:
\begin{enumerate}
\setlength{\itemsep}{2pt}\setlength{\parskip}{0pt}
\item \emph{Coherent scattering and broadband transport.} A cumulative-coordinate scattering operator and magnitude-preserving M\"obius phase transform preserve energy conservation and reciprocity, while dual-weight transport tracks coherent mean pressure and unresolved variance.
\item \emph{Deterministic near-field simulation.} A channel-first GPU pipeline combines continuous element-signal synthesis, deterministic accumulation, and spherical-focus beamforming, with integrated environmental and receiver-chain modeling.
\item \emph{Physical and experimental validation.} We validate the core physical and numerical properties of MarisSim, compare it against four controlled 3D forward-model baselines using real Oculus~M1200d data, and demonstrate zero-shot Sim-to-Real segmentation with 23.76\%~IoU, reaching 92.7\% of the real-data-trained model's performance.
\end{enumerate}

\section{Related Work}\label{sec:related}
\subsection{Sonar Simulators and Channel-Level Synthesis}
Existing sonar simulation frameworks adopt different approaches to balance computational efficiency and acoustic fidelity. Rasterization- and intensity-based methods primarily focus on geometric visibility and efficient image generation. Stonefish~\cite{cerqueira2017,cieslak2019} uses GPU-based rendering to generate sonar returns from visible surfaces, while HoloOcean~\cite{potokar2022} extends ray-based simulation to account for multipath reverberation. OceanSim~\cite{song2025} integrates GPU ray tracing into Isaac~Sim for multimodal underwater robotics, whereas ACSim~\cite{wang2025} combines recursive ray tracing with sonar artifact modeling and ground-truth generation. These frameworks provide useful tools for geometric perception and scene-level sonar simulation. However, intensity-based representations do not retain the full complex pressure field and therefore cannot fully reproduce phase interference and coherent speckle statistics.

A complementary approach is to synthesize complex acoustic signals at the channel level before beamforming. Choi et al.~\cite{choi2021} model multibeam sonar responses by coherently summing contributions from point scatterers, while Blachet et al.~\cite{blachet2017} use spatial impulse responses to simulate multibeam echo sounders. These methods preserve complex signal information and provide a basis for modeling coherent acoustic measurements. However, extending channel-level synthesis to general 3D scenes with rough elastic boundaries and recursive multipath interactions remains challenging. MarisSim combines channel-level signal synthesis with GPU ray tracing to address this problem (Table~\ref{tab:sim-compare}).

\begin{table}[!htb]
\centering\small
\caption{Qualitative comparison of representative sonar simulation frameworks relative to the physical capabilities studied in this paper. Symbols denote explicit support (\cmark), partial or simplified support (\pmark), and features outside the cited primary scope (\xmark).}\label{tab:sim-compare}
\smallskip
\renewcommand{\arraystretch}{1.16}
\begin{tabular}{@{}lccccccc@{}}
\toprule
Framework & \shortstack{Coherent\\IQ} & \shortstack{Broad-\\band} & \shortstack{Multi-\\path} & \shortstack{Recip.+\\Energy} & \shortstack{Elastic /\\Layer} & \shortstack{Near-field\\Focus} & \shortstack{Paired\\C/N} \\
\midrule
Stonefish~\cite{cerqueira2017,cieslak2019} & \xmark & \xmark & \xmark & \xmark & \xmark & \xmark & \xmark \\
HoloOcean~\cite{potokar2022} & \xmark & \pmark & \cmark & \xmark & \xmark & \xmark & \xmark \\
OceanSim~\cite{song2025} & \xmark & \pmark & \pmark & \xmark & \xmark & \xmark & \xmark \\
ACSim~\cite{wang2025} & \xmark & \pmark & \cmark & \xmark & \xmark & \xmark & \pmark \\
Choi et al.~\cite{choi2021} & \cmark & \pmark & \pmark & \xmark & \xmark & \cmark & \xmark \\
Blachet et al.~\cite{blachet2017} & \cmark & \cmark & \pmark & \xmark & \xmark & \cmark & \xmark \\
BELLHOP~\cite{porter1987,porter2011} & \pmark & \pmark & \cmark & \xmark & \pmark & \xmark & \xmark \\
\midrule
\textbf{MarisSim (Ours)} & \cmark & \cmark & \cmark & \cmark & \cmark & \cmark & \cmark \\
\bottomrule
\end{tabular}
\end{table}

\subsection{Propagation and Rough-Surface Scattering Theories}
Classical ocean-acoustic models, including Gaussian beam tracing~\cite{porter1987} and BELLHOP~\cite{porter2011}, primarily address long-range underwater propagation, where refraction, caustics, and water-column structure play important roles. MarisSim targets a different operating regime: short-range sonar imaging and underwater manipulation (0.5--10~m), where rough-surface scattering and finite-aperture near-field effects are particularly relevant.

For rough interfaces, established theories such as Voronovich's small-slope approximation (SSA)~\cite{voronovich1985,thorsos1995} and elastic perturbation theory~\cite{jackson1998} describe acoustic scattering in terms of surface roughness and material properties. However, incorporating these models directly into recursive multipath tracing becomes challenging when planar reflection responses vary rapidly near critical angles or thin-plate resonances. MarisSim adopts a factorized approach in which planar elastic and layered-boundary models determine the available reflected energy at each incidence angle, while a cumulative-coordinate operator redistributes this energy over scattering directions. This formulation preserves energy conservation and acoustic reciprocity simultaneously, providing a consistent basis for coherent rough-surface scattering in general 3D scenes.

\section{Method}\label{sec:method}
\subsection{Simulation Framework}\label{sec:overview}
\begin{figure}[!htb]
\centering
\includegraphics[width=\linewidth]{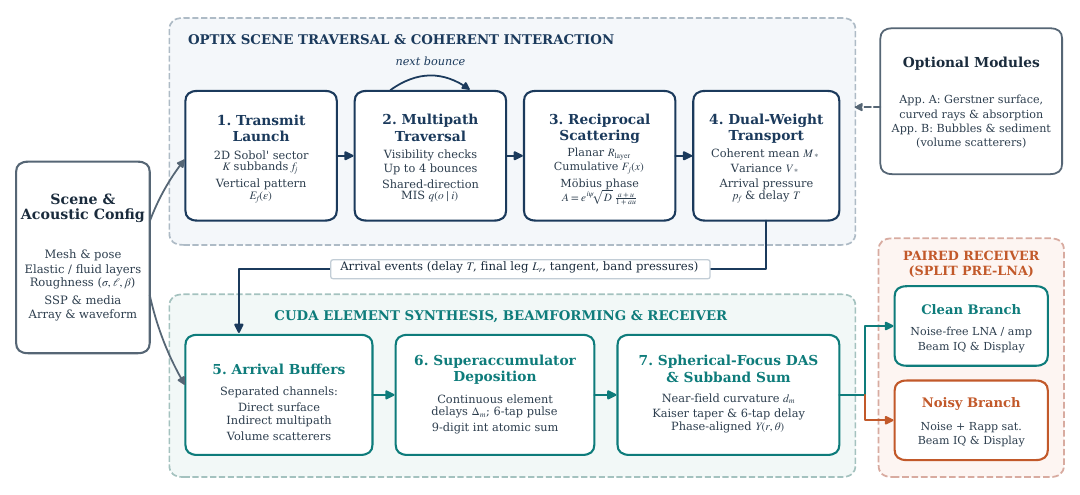}
\caption{Overall architecture of MarisSim. The upper pipeline performs acoustic scene traversal in OptiX, including multipath propagation, coherent surface scattering, and broadband transport. The resulting arrival events are passed to the CUDA processing stage for element-signal synthesis, deterministic accumulation, and near-field beamforming. The receiver pipeline then splits into clean and noisy branches before nonlinear amplification, producing paired beamformed IQ outputs.}\label{fig:pipeline}
\end{figure}

MarisSim adopts a channel-first architecture that decouples OptiX-based scene traversal from CUDA-based array synthesis and receiver processing (Figure~\ref{fig:pipeline}). Given the scene geometry, poses, acoustic material and roughness parameters, medium properties, and sonar configuration, OptiX traces monochromatic or multi-subband paths across shared geometry while evaluating surface scattering and broadband transport. At each surface interaction, direct visibility to the receiving array is tested independently of path continuation, allowing occluded paths to still contribute through higher-order multipath. The resulting direct, indirect, and volume-scattering contributions---each encoding complex amplitude, propagation delay, path geometry, arrival direction, and frequency band---are written to separate arrival buffers.

In the CUDA stage, these buffered arrivals are synthesized into continuous-time element signals, deterministically accumulated, and combined via near-field delay-and-sum beamforming before receiver processing. To generate strictly paired supervision data, the receiver pipeline splits into clean and noisy branches prior to the nonlinear low-noise amplifier (LNA), sharing identical arrivals and surface realizations: the clean branch preserves the noise-free signal, whereas the noisy branch incorporates receiver impairments and nonlinear amplification, with both branches outputting beamformed IQ data. Environmental propagation, volume scattering, and receiver-chain models integrate directly into this pipeline without modifying the core surface-scattering formulation (Appendices~\ref{app:prop}--\ref{app:rx}).

\subsection{Reciprocal Coherent Scattering Model}\label{sec:scatter}
The scattering model must account for both the angle-dependent reflection of elastic or layered boundaries and the redistribution of energy caused by surface roughness. These effects become particularly challenging near critical angles and thin-plate resonances, where the planar reflection response can vary rapidly. MarisSim separates these two aspects: planar boundary models determine the available reflected energy, while a reciprocal scattering operator distributes that energy over outgoing directions.

\begin{figure}[!htb]
\centering\includegraphics[width=\linewidth]{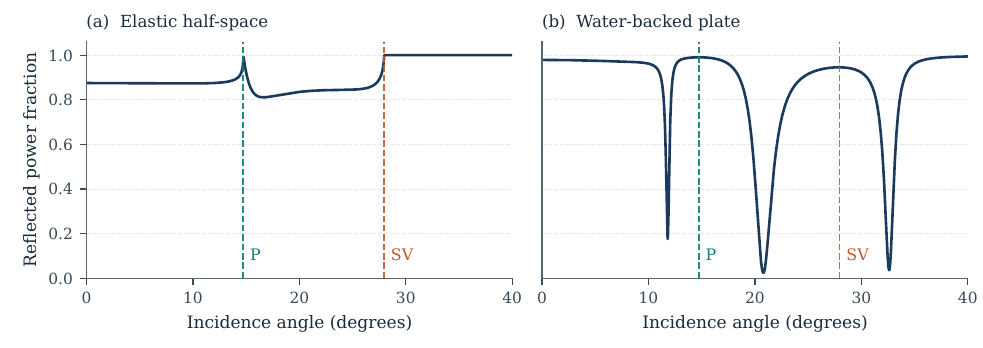}
\caption{Power reflection at 1.2~MHz for a solid (\(Z_p=45\)~MRayl, \(v_p=5900\)~m/s, \(v_s=3200\)~m/s) in water (\(c_w=1500\)~m/s, \(Z_w=1.5\)~MRayl). (a) Lossless half-space. (b) A 2~mm water-backed layer with 7~Np/m attenuation in both modes. Dashed lines mark lossless critical angles.}\label{fig:interfaces}
\end{figure}

\paragraph{Planar boundary reflection.}
Let \(c_i\) and \(c_o\) denote the incident and outgoing direction cosines relative to the surface normal (written \(c\) when generic). For fluid interfaces, the reflection coefficient is determined by the acoustic impedance and vertical wavenumber. For elastic half-spaces and finite layered plates, the model additionally accounts for compressional and shear waves, material attenuation, and plate thickness. The resulting reflection coefficients, \(R_\infty\) and \(R_{\mathrm{layer}}\), describe the angle- and frequency-dependent planar response~\cite{knott1899,lamb1917,fiorito1979}, as given in Eqs.~(\ref{eq:r-half}) and~(\ref{eq:r-layer}):
\begin{equation}\label{eq:r-half}
 z_p=\rho_*d^2/q_p,\qquad z_s=4\rho_* u\gamma_s^2 q_s,\qquad
 R_{\infty}=\frac{c(z_p+z_s)-1}{c(z_p+z_s)+1},
\end{equation}
\begin{equation}\label{eq:r-layer}
 R_{\mathrm{layer}}=\frac{c(\bar Z+y_b Z_+Z_-)-(1+y_b\bar Z)}
 {c(\bar Z+y_b Z_+Z_-)+(1+y_b\bar Z)},
\end{equation}
where \(\rho_*=Z_pc_w/(Z_wv_p)\), \(s_j=c_w/v_j+i\alpha_j/k\), and \(q_j=\sqrt{s_j^2-(1-c^2)}\) (\(j\in\{p,s\}\), nonnegative imaginary part) for water impedance \(Z_w\), water sound speed \(c_w\), wavenumber \(k=2\pi f/c_w\), compressional impedance \(Z_p\), wave speeds \(v_j\), and attenuations \(\alpha_j\); \(u=1-c^2\), \(\gamma_s=1/s_s^2\), and \(d=1-2u\gamma_s\); and for plate thickness \(h_p\), \(e_j=\exp(ikq_jh_p)\), \(Z_\pm=\sum_j z_j[(1\pm e_j)/(1\mp e_j)]\), \(\bar Z=(Z_++Z_-)/2\), and backing admittance \(y_b\) (water: \(y_b=c\); air: \(y_b=(Z_w/Z_b)\sqrt{1-(1-c^2)(c_b/c_w)^2}\)). Figure~\ref{fig:interfaces} highlights the sharp critical-angle and Lamb-resonance transitions motivating adaptive angular tabulation.

\paragraph{Cumulative-coordinate scattering.}
Given the planar reflection response~\cite{eckart1953}, the available reflected power is partitioned into coherent specular, long-scale roughness, and short-scale roughness components. The corresponding power budgets are defined in Eq.~(\ref{eq:budgets}):
\begin{equation}\label{eq:budgets}
 b_0(c)=\eta(c)\exp[-(2k\sigma c)^2],\qquad I=\eta-b_0,\qquad b_2=w(c)I,\qquad b_1=I-b_2,
\end{equation}
where \(\eta(c)=(1-\lambda_{\mathrm{loss}})\min\{1,|R(c,f)|^2\}\) with RMS height \(\sigma\) and optional loss \(\lambda_{\mathrm{loss}}\), and \(w(c)=\beta/[\beta+(1-\beta)c]\) for elastic layers (\(w=\beta\) otherwise, with optional angular capping returning excess energy to \(b_1\)). To redistribute each component while preserving its angular energy distribution, MarisSim maps the incident and outgoing directions to cumulative reflected-power coordinates. A symmetric conditional scattering kernel is then applied in this transformed domain, yielding the operator in Eq.~(\ref{eq:coupled}):
\begin{equation}\label{eq:coupled}
 D_j(i,o)=\frac{2b_j(x_i)b_j(x_o)}{B_j}\,P_j(F_j(x_i),F_j(x_o),\Delta\phi),
\end{equation}
where \(x=c^2\), \(B_j=\int_0^1 b_j(x)\,dx\), \(F_j(x)=B_j^{-1}\int_0^x b_j(t)\,dt\) (\(j\in\{0,1,2\}\)), and \(\Delta\phi\) is the azimuth difference. This construction ensures reciprocity under the exchange of incident and outgoing directions while preserving the prescribed reflected-power budget over the outgoing hemisphere.

The angular kernel is constructed using a folded spherical von Mises--Fisher distribution~\cite{fisher1953} centered on the mirror-reflection direction (Eq.~(\ref{eq:vmf})):
\begin{equation}\label{eq:vmf}
 P_\kappa=\frac{\kappa\,e^{-\kappa(1-ab+s\cos\Delta\phi)}(1+e^{-2\kappa ab})}{2\pi(1-e^{-2\kappa})},
\end{equation}
where \(s=\sqrt{1-a^2}\sqrt{1-b^2}\) (with limit \(1/(2\pi)\) as \(\kappa\to0\)). Its concentration controls the angular spread of the scattered energy, allowing the specular and roughness components to exhibit different directional distributions (with specular width \(\kappa_0=4\ln2/\Theta^2\) and rough-lobe concentrations \(\kappa_1,\kappa_2\) following Kirchhoff Gaussian-spectrum second moments~\cite{thorsos1988}).

\begin{figure}[!htb]
\centering
\includegraphics[width=\linewidth,height=\textheight,keepaspectratio]{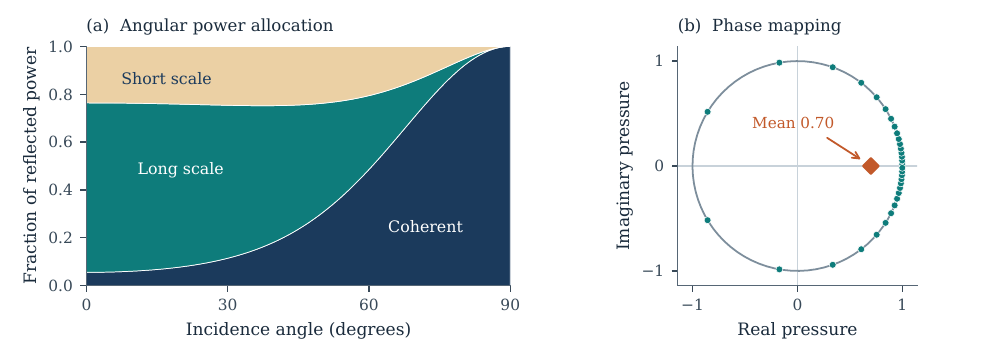}
\caption{Analytical scattering controls. (a) Elastic-layer power partition (\(k\sigma=0.85\), \(\beta=0.25\)) normalized to available reflection. (b) Disk-preserving M\"obius phase map on 32 uniformly spaced unit phasors: every sample retains unit modulus while achieving a prescribed coherent mean of 0.70 (diamond).}\label{fig:scattering}
\end{figure}

\paragraph{Magnitude-preserving M\"obius phase.}
Surface micro-relief \(h\) is realized in object coordinates using 16 Box--Muller Fourier modes~\cite{shinozuka1972,box1958}, with amplitudes chosen to reproduce a Gaussian spatial covariance of the form \(\sigma^2\exp(-\|\Delta\vec x\|^2/\ell^2)\), where \(\sigma\) and \(\ell\) denote the RMS height and correlation length, respectively. For elastic layers, an extended roughness model distributes the correlation length \(\ell_s\) over 17 logarithmically spaced quadrature nodes. The resulting surface relief contributes to the phase of each scattering sample through the incident and outgoing path directions.

Let \(D=D_0+D_1+D_2\) denote the total scattering power density, and let \(a=\sqrt{D_0/D}\) be the coherent fraction for \(D>0\). The diffuse contributions are combined into a unit phasor \(u\), weighted by the square roots of their respective power densities and incorporating the relief-induced phase \(-kh(c_i+c_o)\). Given the prescribed circular mean phase \(\psi\), the M\"obius transform~\cite{mccullagh1996} maps \(u\) to the complex amplitude in Eq.~(\ref{eq:mobius}):
\begin{equation}\label{eq:mobius}
 A=e^{i\psi}\sqrt{D}\,\frac{a+u}{1+au}.
\end{equation}
For \(|u|=1\) and \(0\leq a<1\), the transformation preserves the magnitude of every sample, \(|A|=\sqrt{D}\), while its circular average is \(e^{i\psi}\sqrt{D_0}\) (Figure~\ref{fig:scattering}b). Thus, the coherent mean can be controlled independently of the per-sample scattering power. Using fixed object-space surface realizations also maintains complex reciprocity under the exchange of incident and outgoing directions. The zero-short-scale case is handled separately, as described in Appendix~\ref{app:verif}.

\subsection{Broadband Dual-Weight Transport}\label{sec:transport}
Broadband coherent simulation requires consistent treatment of both the mean acoustic field and the fluctuations caused by unresolved surface roughness. These contributions behave differently under ray subdivision: the coherent field amplitude scales linearly with the sampled solid angle \(\Delta\Omega\), whereas independent micro-rough fluctuations scale as \(\sqrt{\Delta\Omega}\). Using a single transport weight for both can therefore bias the coherent pressure or distort speckle statistics.

MarisSim addresses this problem by tracking the coherent mean \(M\), unresolved variance \(V\), and sampled complex contribution \(U\) separately (initialized to \(1,0,1\)). Under the harmonic convention \(\exp(ikL-i\omega t)\), a broadband run with center frequency \(f_0\), fractional bandwidth \(W\), and \(K>1\) subbands evaluates \(f_j=f_0(1+Wt_j)\) with \(t_j=\frac{j}{K-1}-\frac{1}{2}\) for \(j=0,\ldots,K-1\) (\(t_0=0\) for monochromatic pings). Following the rendering equation~\cite{kajiya1986}, a shared outgoing direction is sampled using a multiple importance sampling (MIS) mixture~\cite{veach1995} \(q(o\mid i)=\frac{1}{K}\sum_f q_f(o\mid i)\) across frequency subbands (where \(q_f=c_oD_f(i,o)/\widehat\eta_f\) for \(\widehat\eta_f>0\)). The same geometric path is then evaluated at all subband frequencies, preserving their spatial and temporal alignment. At each surface interaction, the three transported quantities are updated according to Eq.~(\ref{eq:transport}):
\begin{equation}\label{eq:transport}
 M'=\sqrt{w}\,Mm,\qquad V'=w\!\left[VD+|M|^2(D_1+D_2)\right],\qquad U'=\sqrt{w}\,UA,
\end{equation}
where \(m=\mathbb{E}[A]\) and \(w=c_o/q\). This dual-weight formulation accounts for the different scaling behaviors of coherent and unresolved contributions while maintaining consistent statistics across ray subdivisions.

Setting \(H_0 = L_1 f_0 / c_0\) from the first leg (center frequency \(f_0\), reference sound speed \(c_0\)) and dividing by \(\sqrt{q}\) at each continuation to obtain \(H_p\), the terminal receiver connection (\(w = c_o\)) combines the accumulated mean \(M_*\) and unresolved variance \(V_*\) into the complex acoustic contribution \(C_f = \Delta\Omega\,H_p M_* + \xi\sqrt{\Delta\Omega\,V_*}\operatorname{ph}(U_* - M_*)\), where \(\operatorname{ph}(z)=z/|z|\) and \(\xi \in \{-1, 1\}\) is a single equiprobable random sign shared across subbands to preserve their joint statistical structure. The resulting contribution is then evaluated for each frequency band, incorporating propagation delay, path length, absorption, transmit and receive directivity, and volume-scattering transmission. The resulting band-resolved complex pressure is given by Eq.~(\ref{eq:pressure}):
\begin{equation}\label{eq:pressure}
 p_f=S E_f(\epsilon_{\mathrm{tx}}) E_f(\epsilon_{\mathrm{rx}})\frac{C_f T_f^{\mathrm{vol}}}{4\max(0.15,L_r)}\,10^{-a_w L/20} e^{i2\pi fT},
\end{equation}
where \(S=S_0/\sqrt{\Theta V_{\mathrm{el}}}\) is the source scale, \(L_r\) is the final leg length, \(T\) is the propagation delay, \(L\) is the total path length, \(a_w\) is bulk absorption (dB/m), \(E_f\) are elevation patterns, and \(T_f^{\mathrm{vol}}\) is volume-scattering transmission. Contributions from different propagation paths are accumulated coherently, preserving the interference terms between overlapping arrivals.

\subsection{Channel Synthesis and Near-Field Beamforming}
The band-resolved acoustic arrivals obtained from the propagation stage are converted into continuous signals at individual receiving elements before beamforming. For an arrival with apparent range \(r_a=c_0T/2\), final propagation length \(L_r\), and array-axis direction cosine \(u_y\), the exact spherical distance to element \(m\) at position \(y_m\) is \(L_m = \sqrt{L_r^2 + y_m^2 - 2L_r u_y y_m}\), yielding the cancellation-free differential path length \(\Delta_m = y_m(y_m - 2L_r u_y)/(L_m + L_r)\). Each arrival is deposited into the element signal using a six-tap pulse response with shifted range \(r_{am} = r_a + \Delta_m/2\), phase shift \(e^{ik_f \Delta_m}\), spherical spreading ratio \(L_r/L_m\), and incident directivity, preserving fractional-sample delays and phase information. The resulting element signals are accumulated separately for each frequency subband.

Near-field beamforming must account for the curvature of the spherical wavefront across the receiving aperture~\cite{jiang2010}. MarisSim therefore computes the exact spherical delay \(d_m = \sqrt{(r\cos\theta)^2 + (r\sin\theta - y_m)^2} - r\) (quantized to \(\tilde{d}_m\)) from each image point to every array element for phase alignment. A weighted delay-and-sum (DAS) operation combining Kaiser apodization weights \(w_m\)~\cite{kaiser1980}, steering factor \(G_m\), and six-tap Gaussian-windowed sinc interpolation~\cite{whittaker1915,laakso1996} produces the beamformed response. The resulting subband outputs are then phase-aligned and combined to form the broadband complex image, as described in Eq.~(\ref{eq:das}):
\begin{equation}\label{eq:das}
 Y_f(r,\theta)=\sum_m w_m G_m X_{mf}(r+\tilde d_m/2)e^{-ik_f\tilde d_m},\qquad
 Y(r,\theta)=\sum_{j=0}^{K-1}\frac{e^{-8t_j^2}}{\sum_l e^{-8t_l^2}}Y_{f_j}(r,\theta)\,e^{-2i(k_{f_j}-k_0)r},
\end{equation}
where \(X_{mf}\) is the synthesized complex channel signal at element \(m\) and subband \(f\), and \(k_0=2\pi f_0/c_0\).

\begin{figure}[!htb]
\centering\includegraphics[width=\linewidth]{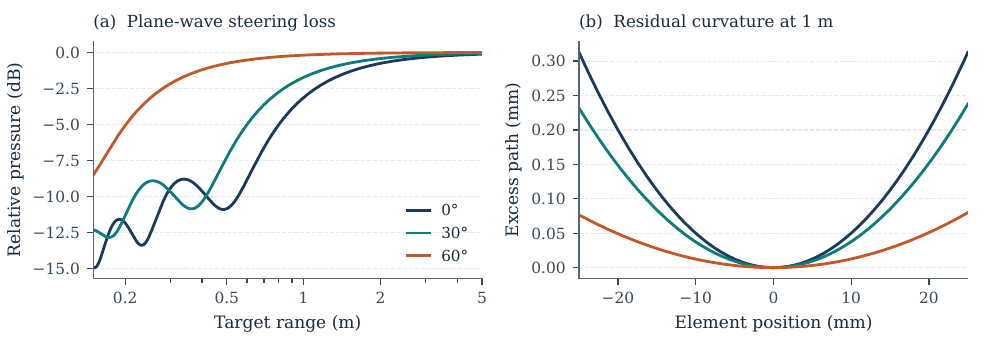}
\caption{Analytical near-field curvature benchmark for 160 uniformly weighted elements spanning 50~mm at \(f_0=2.1\)~MHz and \(c_0=1500\)~m/s. (a) Plane-wave steering pressure relative to exact spherical focusing. (b) Residual path length at 1~m after plane-wave alignment.}\label{fig:focus}
\end{figure}

Unlike conventional plane-wave steering, which approximates the incoming wavefront as locally planar, spherical focusing compensates for the range-dependent path differences across the array. These differences become significant when the target is close to the receiver and the aperture is large relative to the propagation distance. For a 50~mm aperture with 160 elements at 2.1~MHz and a target range of 1~m, plane-wave steering introduces a residual path difference of 0.312~mm at the aperture edge, resulting in a 3.13~dB loss in broadside coherent pressure relative to exact spherical focusing (Figure~\ref{fig:focus}).

\subsection{Deterministic GPU Engine and Receiver Pipeline}
MarisSim uses OptiX~\cite{parker2010} for ray traversal and CUDA for array synthesis and receiver processing. To ensure reproducible sampling, per-beam binary-shifted 2D Sobol' sequences~\cite{sobol1967} are organized into 32-ray coherence groups, while independent Philox counters~\cite{salmon2011} provide deterministic random streams for surface and receiver sampling. Consequently, repeated simulations with identical scene configurations and poses produce consistent sampling realizations.

Deterministic accumulation is particularly important when strong multipath contributions undergo destructive interference. To avoid order-dependent floating-point errors, MarisSim uses a nine-digit signed integer superaccumulator~\cite{neal2015} with base-\(2^{32}\) digits and a quantization step of \(2^{-149}\). Accumulated values are reduced in a fixed order before conversion to floating-point pressure, ensuring reproducible results independent of thread execution order.

Direct, indirect, and volume-scattering arrivals are stored in separate buffers, which are reused across frequency subbands to limit memory consumption. For a 160-element array and 352 range bins, the allocated buffers require 23.2~MiB.

Beyond acoustic propagation, MarisSim incorporates environmental propagation, volume scattering, and receiver-chain impairments to reproduce the major sources of sonar image degradation. Environmental propagation supports height-field or Gerstner free surfaces~\cite{gerstner1809}, stratified sound-speed profiles~\cite{mackenzie1981,masetti2020}, rigid-body receiver motion~\cite{rodrigues1840}, finite-element directivity~\cite{ocheltree1989}, and Francois--Garrison seawater absorption~\cite{francois1,francois2} (Appendix~\ref{app:prop}). Volume effects combine coherent surface speckle and multipath reverberation with dilute scattering from suspended sediments and gas bubbles, modeled via seawater density and viscosity~\cite{millero1981,sharqawy2010}, particle scattering and attenuation~\cite{thorne2008,urick1948}, and resonant bubbly-medium acoustics~\cite{minnaert1933,prosperetti1977,commander1989,jech2015,foldy1945} (Appendix~\ref{app:volume}). The receiver model accounts for electronic noise, element-wise gain and phase errors, and nonlinear amplifier saturation using the Rapp model~\cite{rapp1991}. Optional processing further includes range-correlated noise, 16-bit IQ quantization, and display dynamic-range compression~\cite{giannoulis2012}. These components are integrated into the receiver pipeline, with clean and noisy outputs generated from the same acoustic arrivals before nonlinear amplification (Appendix~\ref{app:rx}).

\section{Experiments}\label{sec:exp}
We evaluate MarisSim through four sets of experiments. First, we examine its core physical properties and computational performance, including coherent interference, near-field focusing, scattering conservation, and GPU runtime (Section~\ref{sec:gpu-exp}). We then evaluate its fidelity against real Oculus~M1200d sonar data and compare it with four controlled 3D forward-model baselines (Section~\ref{sec:tank-exp}). An ablation study investigates the contributions of multipath propagation, broadband modeling, and elastic boundary physics (Section~\ref{sec:ablation}). Finally, we assess the usefulness of MarisSim-generated data through zero-shot Sim-to-Real target segmentation on real sonar images (Section~\ref{sec:downstream}). Exhaustive numerical verification and sub-bin localization diagnostics are deferred to Appendix~\ref{app:verif}.

\subsection{Core Physics and Computational Performance}\label{sec:gpu-exp}
We first evaluate the physical consistency and computational performance of MarisSim through controlled tests at 2.1~MHz in homogeneous water (\(c_0=1500\)~m/s), using a 4.5~mm pulse parameter, a uniform receiving aperture, and disabled receiver noise.

\paragraph{Coherent interference.}
We test phase-sensitive signal synthesis using two adjacent \(100\times200\)~mm fluid panels with an impedance of 9~MRayl. The panels share two launch cells separated by \(0.002^\circ\). One panel is fixed at 1~m, while the other is translated in increments of \(c_0/(16f_0)\). Each panel is first simulated independently to obtain \(p_1\) and \(p_2\), followed by a joint simulation producing \(p_{12}\). Across nine displacement settings, the relative error in coherent linearity remains below \(8.2\times10^{-8}\). The coherent-to-incoherent power ratio decreases from 1.9999 at zero displacement to \(8.35\times10^{-5}\) at a displacement of 0.179~mm, demonstrating near-complete half-wavelength cancellation, before recovering to 1.9999 at 0.357~mm.

\paragraph{Near-field focusing and specular response.}
We evaluate spherical focusing using a 200~mm square panel and a 160-element receiving array with a 50~mm aperture. Relative to exact spherical focusing, plane-wave steering produces pressure losses of \(-10.63\), \(-2.98\), and \(-0.60\)~dB at ranges of 0.5, 1, and 2~m, respectively. These results closely follow the corresponding phase-only predictions of \(-10.84\), \(-3.13\), and \(-0.76\)~dB. We also examine the sensitivity of specular response to angular width by integrating a \(4^\circ\times4^\circ\) field at 1~m using three random seeds, 129 beams, and 257 rays per beam. The central pressure magnitudes are 19.91, 28.11, and 34.55 for angular widths of \(0.2^\circ\), \(0.4^\circ\), and \(0.8^\circ\), respectively. Coarsening the sampling to \(65\times129\) changes these values by less than 0.09~dB.

\begin{figure}[!htb]
\centering\includegraphics[width=\linewidth]{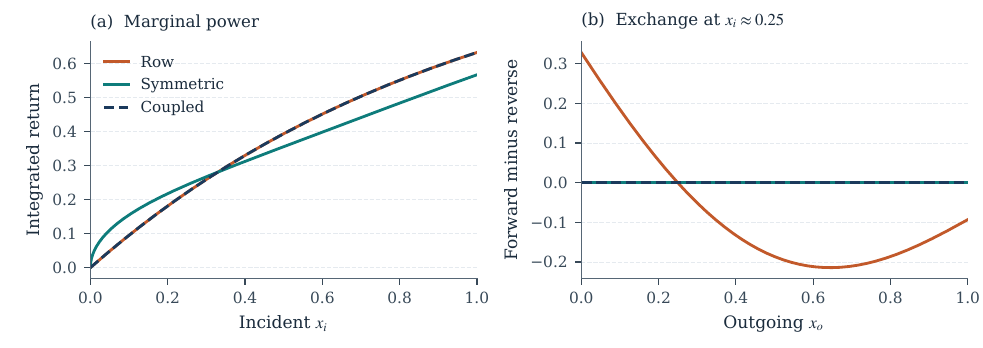}
\caption{Controlled comparison of angular normalizations at \(\kappa=4\). (a) Row scaling and cumulative coupling match the exact marginal power, whereas symmetric scaling shifts energy toward lower cosines. (b) At \(x_i\simeq0.25\), row scaling breaks directional exchange symmetry while both symmetric forms lie on zero.}\label{fig:control}
\end{figure}

\paragraph{Reciprocity and energy conservation.}
We compare three angular scattering constructions using \(b(x)=1-e^{-x}\), unit reflectance, \(2k\sigma=1\), and total mass \(B=e^{-1}\). The methods are row scaling, symmetric geometric-mean scaling, and cumulative-coordinate coupling. Numerical integration with 512-point Gauss--Legendre quadrature reveals that row scaling violates reciprocity, with an error of 0.2113 at \(\kappa=4\), whereas symmetric scaling violates energy conservation, with an error of 0.1268. In contrast, cumulative-coordinate coupling satisfies both properties to numerical precision, with errors no greater than \(4.3\times10^{-14}\) across the tested concentration parameters (Figure~\ref{fig:control} and Table~\ref{tab:control}).

\begin{table}[!htb]
\centering\small
\caption{Mass-normalized reciprocity (\(E_R\)) and energy-conservation (\(E_B\)) errors using 512 quadrature nodes per coordinate. Symmetric and coupled \(E_R\) vanish identically by construction.}\label{tab:control}
\smallskip
\begin{tabular*}{.95\linewidth}{@{\extracolsep{\fill}}lrrrr@{}}
\toprule
\(\kappa\) & Row \(E_R\) & Row \(E_B\) & Symmetric \(E_B\) & Coupled \(E_B\)\\
\midrule
1 & 0.2724 & \(1.1\times10^{-15}\) & 0.1941 & \(4.9\times10^{-15}\)\\
4 & 0.2113 & \(8.2\times10^{-15}\) & 0.1268 & \(2.3\times10^{-14}\)\\
16 & 0.1243 & \(3.1\times10^{-14}\) & 0.0510 & \(4.3\times10^{-14}\)\\
\bottomrule
\end{tabular*}
\end{table}

\paragraph{Deterministic GPU performance.}
We measure per-ping runtime on an RTX~3090 using a \(1.4\times0.2\)~m panel, a \(60^\circ\times12^\circ\) field of view, 256 beams, 32 rays per beam, 352 range bins, and 160 receiving elements. Across 30 runs per configuration, all clean beam-IQ outputs are byte-identical. The measured wall-clock latency is 6.45~ms for single-band simulation and 17.07~ms for five-band simulation with 18\% fractional bandwidth. These measurements include Python dispatch and output-buffer readback. Detailed timing results are reported in Table~\ref{tab:gpu-cost}.

\begin{table}[!htb]
\centering\small
\caption{Per-ping GPU latency (ms) after five warmups (30 calls per row) on a shared RTX~3090. CUDA events capture ray traversal (with truth capture), array synthesis/focusing, readback, and total kernel time; Wall includes Python dispatch and returned buffers. Columns report medians except Wall~p95.}\label{tab:gpu-cost}
\smallskip
\begin{tabular}{@{}ccccccc@{}}
\toprule
Bands & Trace & Array & Readback & CUDA total & Wall & Wall p95\\
\midrule
1 & 2.79 & 1.23 & 0.51 & 4.57 & 6.45 & 9.59\\
5 & 3.26 & 10.88 & 0.50 & 15.11 & 17.07 & 21.27\\
\bottomrule
\end{tabular}
\end{table}

\subsection{Real-Data Evaluation and Cross-Simulator Comparison}\label{sec:tank-exp}
We evaluate MarisSim using real sonar measurements of a submerged model aircraft recorded by an Oculus~M1200d at 2.1~MHz. The dataset contains camera-tracked trajectories and corresponding sonar pings on a \(352\times256\) polar grid, covering ranges from 0 to 1.02~m. Simulation parameters are calibrated using 541 P2 pings and kept fixed for evaluation on 175 held-out P2 pings and 2,098 pings from a second trajectory (P5).

\begin{figure}[!htb]
\centering
\includegraphics[width=.90\linewidth,height=.68\textheight,keepaspectratio]{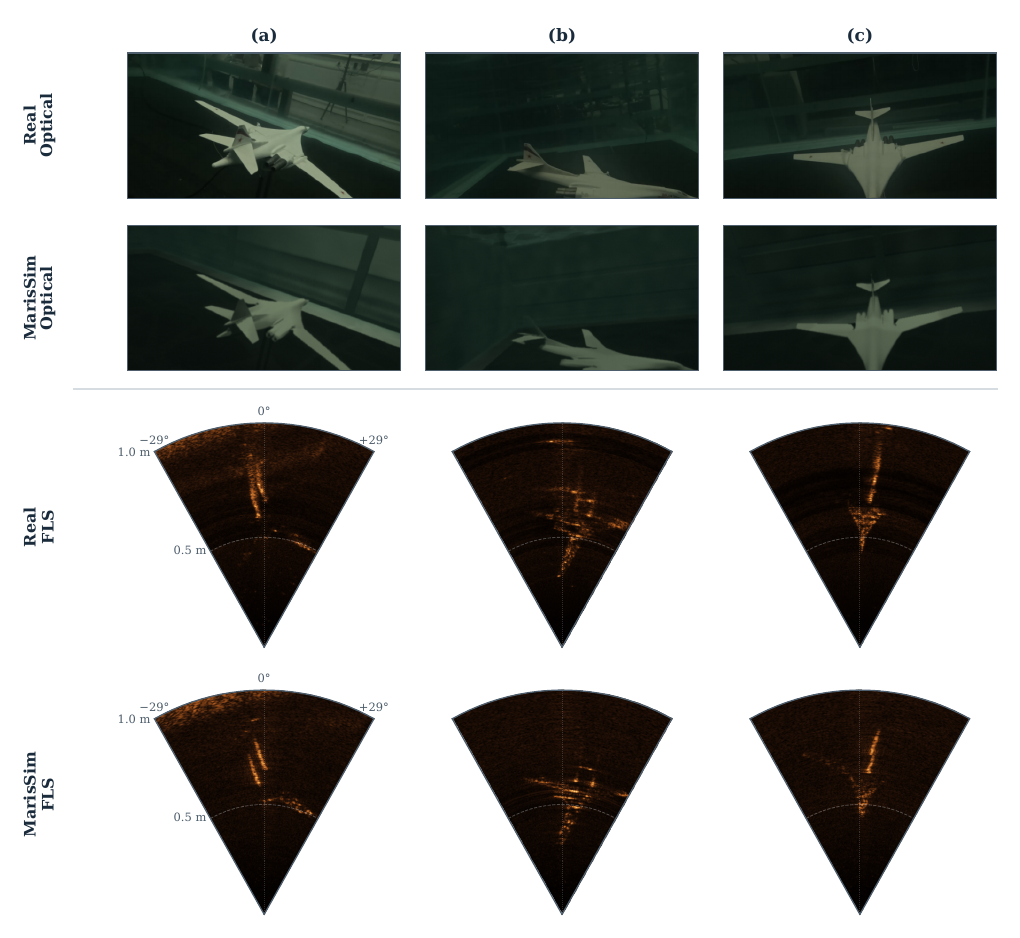}
\caption{Multimodal Sim-to-Real comparison across held-out P2 (a: ping~0264) and transferred P5 (b: ping~0790; c: ping~1052). Top rows pair real underwater camera frames with co-registered offline \texttt{MarisWater} renders; bottom rows pair recorded Oculus~M1200d 8-bit displays with locked-parameter MarisSim replays on the native \(58.6^\circ\) polar fan (0--1.02~m).}\label{fig:tank-comp}
\end{figure}

\paragraph{Real-data evaluation.}
Figure~\ref{fig:tank-comp} shows that MarisSim reproduces the target geometry and its spatial correspondence with recorded sonar images across different poses. This agreement is also reflected in target-region intensity statistics. On the P5 transfer sequence, the proportion of aircraft-mask cells above an intensity level of 70 is 3.63\% for MarisSim and 3.68\% for the real measurements (Table~\ref{tab:tank}). However, simulated echoes exhibit brighter flanks around isolated strong peaks, with normalized flank brightness of 0.329 compared with 0.290 in the recorded data at offsets 3--6. This difference suggests that the overall target coverage is well reproduced, while the local echo profile still requires refinement.

\begin{table}[!htb]
\centering\small
\caption{Quantitative tank coverage and isolated-peak flank brightness across held-out P2 (175 pings) and transferred P5 (2,098 pings).}\label{tab:tank}
\smallskip
\begin{tabular}{@{}llrrrrrr@{}}
\toprule
Set & Display & Cells & \(\ge30\) (\%) & \(\ge70\) (\%) & Peaks & 3--6 & 7--16\\
\midrule
P2 & Recorded & 68,311 & 20.46 & 3.91 & 2,332 & 0.284 & 0.157\\
P2 & Simulated & 68,311 & 20.20 & 2.84 & 1,993 & 0.327 & 0.196\\
P5 & Recorded & 825,903 & 19.92 & 3.68 & 26,175 & 0.290 & 0.147\\
P5 & Simulated & 825,903 & 20.54 & 3.63 & 22,782 & 0.329 & 0.193\\
\bottomrule
\end{tabular}
\end{table}

\paragraph{Controlled comparison with 3D forward models.}
To isolate the effects of different acoustic modeling strategies, we implement four representative forward models in PyTorch~CUDA using identical tank and aircraft meshes, 6-DoF poses, material impedances, and sonar configurations. The baselines represent intensity-based rendering with multipath (HoloOcean~3D~\cite{potokar2022}), single-bounce intensity projection (Stonefish/Cerqueira~\cite{cerqueira2017,cieslak2019}), coherent point-scatterer synthesis (DAVE/Choi~\cite{choi2021}), and incoherent multipath accumulation (following the ACSim paradigm~\cite{wang2025}). Their display gain and noise floor are calibrated using 16 evenly spaced P2 frames and fixed before evaluation.

\begin{figure}[!htb]
\centering
\includegraphics[width=\linewidth]{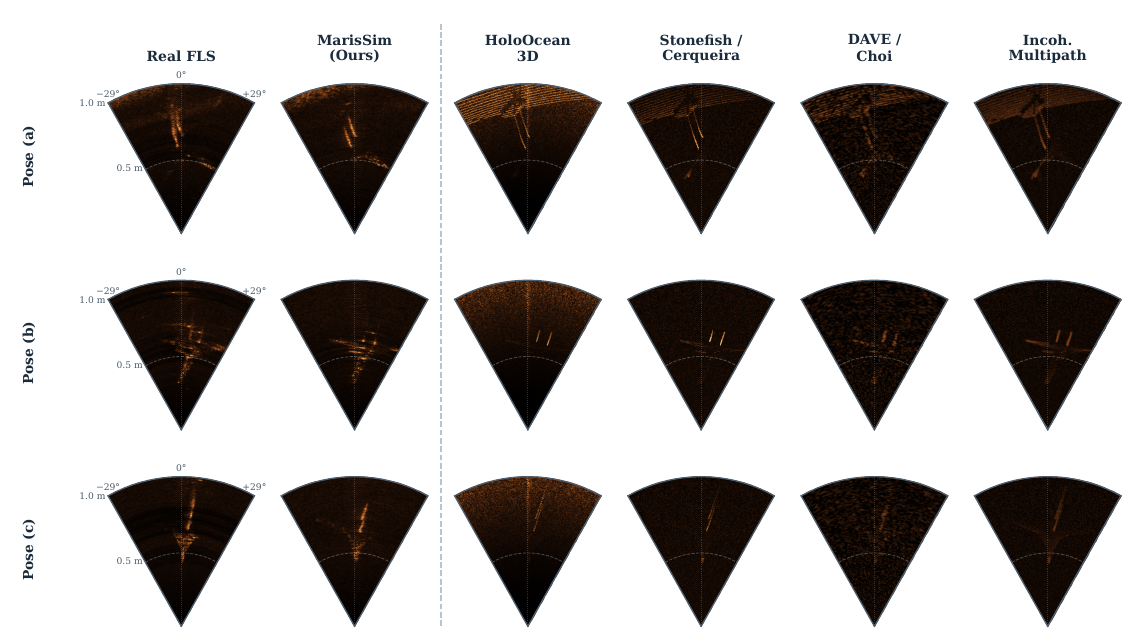}
\caption{Controlled 3D forward-model comparison across the same poses as Figure~\ref{fig:tank-comp} (Pose~(a): P2 ping~0264; Pose~(b): P5 ping~0790; Pose~(c): P5 ping~1052). All baselines share identical geometry, 6-DoF poses, and impedances with P2-fit dynamic-range calibration. Incoherent models yield flat shading/aliasing or overly smooth multipath returns, while random-phase single-bounce beamforming (DAVE/Choi) produces speckle without specular highlights or multipath arcs.}\label{fig:sim-comp}
\end{figure}

Figure~\ref{fig:sim-comp} illustrates the differences between these approaches. Intensity-based models reproduce broad geometric returns but lack the coherent texture and interference patterns found in real measurements. The point-scatterer model produces speckle through complex signal summation, but its single-bounce formulation fails to reproduce specular highlights and multipath arcs. The incoherent multipath model introduces reverberation but cannot preserve interference between overlapping returns. These results indicate that neither geometric multipath modeling nor channel-level coherent synthesis alone is sufficient to reproduce the full range of observed sonar characteristics.

\paragraph{Evaluation metrics.}
Quantitative fidelity is assessed across four complementary groups relative to real Oculus~M1200d pings. Spatial speckle correlation is measured by the error in 2D residual autocorrelation full width at half maximum along range and azimuth (FWHM (R/Az), in bins), while amplitude statistics are evaluated by Nakagami-\(m\) parameter errors on target and background regions (Nak.-\(m\) (T/B)). Local texture similarity is captured by multiscale Sliced Wasserstein distances over \(8\times8\) and \(16\times16\) patches (SWD-8/16), and echo-shape fidelity by the correlation of five-row profiles around isolated strong peaks (Peak Corr). Frozen perceptual distances are measured using DISTS and DINOv2 feature cosine distance. For the ablation study (Table~\ref{tab:ablation}), these tiers are aggregated into a composite loss (Total Loss).

\begin{table}[!htb]
\centering\small
\caption{Quantitative and RTX~3090 latency comparison against controlled 3D forward-model re-implementations on held-out P2~test (175 pings). Lower is better except Peak~Corr (higher is better). \emph{PyTorch~CUDA} baselines trace 12,288 rays/ping; native \emph{OptiX/CUDA} MarisSim reports both interactive Table~\ref{tab:gpu-cost} single-band latency (8,192 rays) and full 524,288-ray tank replay (2,048 rays/beam, 3 bounces).}\label{tab:sim-bench}
\smallskip
\setlength{\tabcolsep}{3.0pt}
\renewcommand{\arraystretch}{1.15}
\resizebox{\linewidth}{!}{%
\begin{tabular}{@{}lcccccccc@{}}
\toprule
Model & \shortstack{FWHM\\(R/Az)$\downarrow$} & \shortstack{Nak.-$m$\\(T/B)$\downarrow$} & \shortstack{SWD-8\\$\downarrow$} & \shortstack{SWD-16\\$\downarrow$} & \shortstack{Peak\\Corr$\uparrow$} & \shortstack{DISTS\\$\downarrow$} & \shortstack{DINOv2\\$\downarrow$} & \shortstack{ms/ping\\(ms/1k rays)} \\
\midrule
HoloOcean 3D~\cite{potokar2022} & 0.19/1.66 & 0.37/0.63 & 0.0404 & 0.0495 & 0.256 & 0.331 & 0.519 & 55.1 (4.48) \\
Stonefish/Cerq.~\cite{cerqueira2017,cieslak2019} & 0.13/1.79 & 0.37/0.38 & 0.0365 & 0.0347 & 0.271 & 0.353 & 0.591 & 37.6 (3.06) \\
DAVE/Choi~\cite{choi2021} & 0.84/2.08 & 0.23/0.18 & 0.0286 & 0.0279 & 0.279 & 0.418 & 0.538 & 37.9 (3.08) \\
Incoh.\ Multipath~\cite{wang2025} & 0.16/1.87 & 0.26/0.18 & 0.0326 & 0.0309 & 0.323 & 0.343 & 0.628 & 63.7 (5.18) \\
\addlinespace[3pt]
\textbf{MarisSim (Ours)} & \textbf{0.05/0.17} & \textbf{0.21/0.15} & \textbf{0.0121} & \textbf{0.0130} & \textbf{0.470} & \textbf{0.168} & \textbf{0.234} & \shortstack[c]{6.45$^*$/300.4\\(0.79/0.57)} \\
\bottomrule
\end{tabular}}
\\[3pt]{\small $^*$Interactive Table~\ref{tab:gpu-cost} 1-band wall time (4.57~ms CUDA; 17.07~ms wall / 15.11~ms CUDA for 5-band); 300.4~ms (p95 301.6~ms) is the full 524,288-ray, 3-bounce tank replay including elastic layers, suspension, and truth buffers.}
\end{table}

The quantitative comparison on the held-out P2 test set (Table~\ref{tab:sim-bench}) further supports this interpretation. MarisSim reduces azimuth autocorrelation FWHM error to 0.17 bins, compared with 1.66--2.08 bins for the baselines. This nearly order-of-magnitude improvement indicates a substantially better match in the spatial organization of sonar echoes. The improvement is also reflected in multiscale texture distances: SWD-8/16 decreases to 0.0121/0.0130, compared with 0.0279--0.0495 for the baselines. Perceptual distances show a similar trend, with DISTS and DINOv2 reaching 0.168 and 0.234, respectively, reducing them by roughly half or more (compared with 0.331--0.418 and 0.519--0.628 for the baselines). The isolated-peak profile correlation also increases to 0.470, compared with 0.256--0.323 for the baselines. Similar trends are observed on a 212-ping subset of the P5 transfer sequence, suggesting that these improvements are not limited to the calibration trajectory.

These improvements are achieved with practical GPU throughput. The full tank replay, using 524,288 rays per ping and three bounces, takes 300.4~ms per ping on an RTX~3090. Its normalized processing cost is 0.57--0.79~ms per 1,000 rays, compared with 3.06--5.18~ms for the PyTorch~CUDA baselines. This indicates that the additional coherent and elastic-scattering calculations can be incorporated without incurring a prohibitive computational cost at the evaluated scene scale.

\subsection{Ablation Study}\label{sec:ablation}
We conduct ablation experiments on the held-out P2 test set to examine the contributions of multipath propagation, broadband modeling, and elastic boundary physics. Specifically, each variant modifies one mechanism while keeping all other settings unchanged: limiting multipath propagation to a single bounce (\(\text{max\_bounces}=1\)), collapsing broadband subbands to a single 2.1~MHz frequency (\(\text{num\_subbands}=1\)), or replacing all elastic and layered materials with impedance-matched fluid interfaces (Fluid-only). We also evaluate near-field focusing separately using the stored simulated channel IQ data.

\begin{table}[!htb]
\centering\small
\caption{Native MarisSim internal module ablation on held-out P2~test (175 pings). Composite loss aggregates physical structure, speckle texture, sparsity/wing, and frozen perceptual tiers (lower is better except Peak~Corr).}\label{tab:ablation}
\smallskip
\setlength{\tabcolsep}{3.5pt}
\renewcommand{\arraystretch}{1.14}
\resizebox{\linewidth}{!}{%
\begin{tabular}{@{}lcccccccc@{}}
\toprule
Variant & \shortstack{Total\\Loss$\downarrow$} & \shortstack{FWHM\\(R/Az)$\downarrow$} & \shortstack{Nak.-$m$\\(T/B)$\downarrow$} & \shortstack{SWD-8\\$\downarrow$} & \shortstack{SWD-16\\$\downarrow$} & \shortstack{Peak\\Corr$\uparrow$} & \shortstack{DISTS\\$\downarrow$} & \shortstack{DINOv2\\$\downarrow$} \\
\midrule
No multipath (1 bounce) & 0.385 & 0.06/0.19 & 0.23/\textbf{0.14} & 0.0126 & 0.0133 & 0.463 & 0.174 & 0.253 \\
Single-band (2.1~MHz) & 0.421 & 0.11/0.24 & 0.31/\textbf{0.13} & 0.0346 & 0.0391 & 0.445 & 0.193 & 0.274 \\
Fluid-only (no shear/layer) & 0.437 & \textbf{0.04}/0.21 & 0.32/0.43 & 0.0202 & 0.0239 & 0.412 & 0.185 & 0.357 \\
\addlinespace[3pt]
\textbf{Full MarisSim} & \textbf{0.374} & 0.05/\textbf{0.17} & \textbf{0.21}/0.15 & \textbf{0.0121} & \textbf{0.0130} & \textbf{0.470} & \textbf{0.168} & \textbf{0.234} \\
\bottomrule
\end{tabular}}
\end{table}

The results in Table~\ref{tab:ablation} show that all three components contribute to the overall simulation fidelity, although their effects differ. Replacing all elastic and layered materials with impedance-matched fluid interfaces causes the largest degradation, increasing the composite loss from 0.374 to 0.437. The DINOv2 distance also rises from 0.234 to 0.357, while the background and target Nakagami-\(m\) errors increase to 0.43 and 0.32, respectively. This indicates that modeling shear-wave and layered-boundary effects is important not only for local reflection behavior but also for reproducing the broader statistical characteristics of sonar images.

Broadband modeling has a particularly strong influence on speckle texture. Replacing the five-band configuration with a single 2.1~MHz band increases SWD-8/16 from 0.0121/0.0130 to 0.0346/0.0391, while the composite loss rises to 0.421. The degradation in multiscale texture statistics suggests that a single-frequency approximation cannot adequately reproduce the frequency-dependent interference patterns present in broadband sonar returns.

Multipath propagation produces a smaller but consistent improvement. Limiting the simulation to one bounce increases the composite loss from 0.374 to 0.385 and reduces peak-profile correlation from 0.470 to 0.463. Its effect on background statistics is comparatively small, suggesting that multipath primarily contributes to the structure of target and environmental returns rather than the overall background distribution.

We further examine the effect of near-field focusing by applying plane-wave DAS to the same stored P2 test channel IQ data used for spherical focusing. Across 160 elements and a target range of 0.30--0.85~m, plane-wave processing reduces the mean top-1\% peak amplitude by 3.33~dB (median: 3.80~dB) and lowers amplitude correlation to 0.618. This confirms that near-field spherical focusing is important for preserving coherent array responses at the tested ranges.

\subsection{Zero-Shot Sim-to-Real Segmentation}\label{sec:downstream}
We further evaluate the practical value of MarisSim-generated data through zero-shot target segmentation on real sonar measurements. Using the same aircraft projection masks, we train identical lightweight 2D U-Nets (approximately 118k parameters) separately on synthetic data from each simulator and on real data as an oracle reference. All models use the same Dice+BCE loss, AdamW optimizer, 20 training epochs, data augmentation, and three random seeds. Training uses 541 P2 frames, while evaluation is performed on 175 held-out real P2 frames without domain adaptation.

\begin{table}[!htb]
\centering\small
\caption{Zero-shot Sim-to-Real aircraft segmentation on held-out real Oculus~M1200d P2~test pings (175 frames; mean\(\pm\)std over 3 seeds for IoU and Dice). Every model trains an identical U-Net on P2~fit (541 frames) with shared masks and augmentation.}\label{tab:seg}
\smallskip
\begin{tabular}{@{}lcccc@{}}
\toprule
Training source (P2 fit) & IoU (\%)\(\uparrow\) & Dice (\%)\(\uparrow\) & Precision (\%)\(\uparrow\) & Recall (\%)\(\uparrow\) \\
\midrule
HoloOcean 3D~\cite{potokar2022} & 2.62 \(\pm\) 0.23 & 5.11 \(\pm\) 0.45 & 2.67 & 58.96 \\
Incoh.\ Multipath~\cite{wang2025} & 5.44 \(\pm\) 1.42 & 10.29 \(\pm\) 2.57 & 8.41 & 19.88 \\
Stonefish/Cerq.~\cite{cerqueira2017,cieslak2019} & 5.59 \(\pm\) 1.39 & 10.56 \(\pm\) 2.48 & 5.77 & \textbf{66.60} \\
DAVE/Choi~\cite{choi2021} & 7.62 \(\pm\) 2.39 & 14.07 \(\pm\) 4.07 & 8.38 & 53.24 \\
\addlinespace[3pt]
\textbf{MarisSim (Ours)} & \textbf{23.76 \(\pm\) 0.27} & \textbf{38.40 \(\pm\) 0.36} & \textbf{28.89} & 57.30 \\
\midrule
Real Oculus M1200d (Oracle) & 25.62 \(\pm\) 0.36 & 40.79 \(\pm\) 0.45 & 30.23 & 62.73 \\
\bottomrule
\end{tabular}
\end{table}

As shown in Table~\ref{tab:seg}, models trained on the baseline simulations transfer poorly to real sonar data. Their IoU scores range from 2.62\% to 7.62\%, with particularly low precision for several methods, indicating substantial false detections in cluttered regions. In contrast, the model trained on MarisSim data achieves 23.76\%~IoU and 38.40\%~Dice. This is approximately 3.1 times the IoU of the strongest baseline, DAVE/Choi, and reaches 92.7\% of the real-data-trained oracle performance of 25.62\%~IoU.

The difference is also reflected in prediction stability. Across three training seeds, the MarisSim model has an IoU standard deviation of 0.27 percentage points, compared with 2.39 percentage points for DAVE/Choi. Its precision of 28.89\% is also substantially higher than that of the simulation baselines, while recall remains comparable. These results suggest that the acoustic characteristics reproduced by MarisSim provide more useful training signals for distinguishing the target from background clutter in real sonar images.

Although a gap remains between synthetic-data training and the real-data oracle, the relatively small difference in IoU indicates that MarisSim-generated data can support effective zero-shot transfer without real-data adaptation. This result provides downstream evidence that improving the physical fidelity of sonar simulation can translate into better performance on real perception tasks.

\section{Discussion and Conclusion}\label{sec:discussion}
\subsection{Limitations and Future Work}
Several limitations remain. The current evaluation is based on Oculus~M1200d tank measurements, and absolute acoustic pressure has not been calibrated against hardware measurements. The simulator also omits edge diffraction, whole-body elastic vibration, dense-suspension multiple scattering, and propagation beyond four bounces. Differences in isolated-peak profiles further indicate room for improvement. In addition, the benefits of paired clean/noisy IQ data for denoising and complex-domain reconstruction remain to be evaluated.

From a modeling perspective, cumulative-coordinate coupling trades exact energy conservation for slightly broader wide-angle tails relative to scalar SSA-1, and finite-plate scans reveal a systematic sub-bin range-centroid bias (median \(\sim0.07\)~bins) upstream of display compression (Appendix~\ref{app:verif}). Regarding benchmarking scope, the controlled baselines in Section~\ref{sec:tank-exp} re-implement published forward-physics equations in PyTorch~CUDA on shared meshes rather than benchmarking upstream third-party engines, and the reported GPU latencies were measured on a shared RTX~3090 rather than an isolated dedicated benchmark machine.

Future work will focus on hardware validation through three experiments~\cite{foote2005}: sub-bin characterization using a translated sphere, angular measurements of plates with independently measured material properties, and controlled two-target interference tests using measured channel IQ data.

\subsection{Conclusion}\label{sec:conclusion}
We presented MarisSim, a GPU-based simulator for coherent forward-looking sonar imaging in general 3D environments. By combining physically consistent scattering, broadband transport, and near-field array processing, MarisSim reproduces acoustic image characteristics more faithfully than the evaluated baselines. Experiments on real sonar data further demonstrate its potential for zero-shot perception, with synthetic-data-trained segmentation reaching 92.7\% of the real-data oracle performance.

\bibliographystyle{IEEEtran}
\bibliography{references}

\begin{thebibliography}{50}
\providecommand{\url}[1]{#1}
\csname url@samestyle\endcsname
\providecommand{\newblock}{\relax}
\providecommand{\bibinfo}[2]{#2}
\providecommand{\BIBentrySTDinterwordspacing}{\spaceskip=0pt\relax}
\providecommand{\BIBentryALTinterwordstretchfactor}{4}
\providecommand{\BIBentryALTinterwordspacing}{\spaceskip=\fontdimen2\font plus
\BIBentryALTinterwordstretchfactor\fontdimen3\font minus \fontdimen4\font\relax}
\providecommand{\BIBforeignlanguage}[2]{{%
\expandafter\ifx\csname l@#1\endcsname\relax
\typeout{** WARNING: IEEEtran.bst: No hyphenation pattern has been}%
\typeout{** loaded for the language `#1'. Using the pattern for}%
\typeout{** the default language instead.}%
\else
\language=\csname l@#1\endcsname
\fi
#2}}
\providecommand{\BIBdecl}{\relax}
\BIBdecl

\bibitem{cerqueira2017}
R.~Cerqueira, T.~Trocoli, G.~Neves, S.~Joyeux, J.~C. Albiez, and L.~Oliveira, ``A novel {GPU}-based sonar simulator for real-time applications,'' \emph{Computers \& Graphics}, vol.~68, pp. 66--76, 2017.

\bibitem{cieslak2019}
P.~Cie\'slak, ``{Stonefish}: An advanced open-source simulation tool designed for marine robotics, with a {ROS} interface,'' in \emph{OCEANS 2019 -- Marseille}, 2019, pp. 1--6.

\bibitem{potokar2022}
E.~Potokar, K.~Ashford, M.~Kaess, and J.~G. Mangelson, ``{HoloOcean}: Realistic sonar simulation,'' in \emph{IEEE/RSJ International Conference on Intelligent Robots and Systems (IROS)}, 2022, pp. 8450--8456.

\bibitem{song2025}
\BIBentryALTinterwordspacing
J.~Song, H.~Ma, O.~Bagoren, A.~V. Sethuraman, Y.~Zhang, and K.~A. Skinner, ``{OceanSim}: A {GPU}-accelerated underwater robot perception simulation framework,'' in \emph{IEEE/RSJ International Conference on Intelligent Robots and Systems (IROS)}, 2025. [Online]. Available: \url{https://arxiv.org/abs/2503.01074}
\BIBentrySTDinterwordspacing

\bibitem{wang2025}
Y.~Wang \emph{et~al.}, ``{ACSim}: A novel acoustic camera simulator with recursive ray tracing, artifact modeling, and ground truthing,'' \emph{IEEE Transactions on Robotics}, vol.~41, pp. 2970--2989, 2025.

\bibitem{choi2021}
W.~S. Choi \emph{et~al.}, ``Physics-based modelling and simulation of multibeam echosounder perception for autonomous underwater manipulation,'' \emph{Frontiers in Robotics and AI}, vol.~8, p. 706646, 2021.

\bibitem{blachet2017}
\BIBentryALTinterwordspacing
A.~Blachet \emph{et~al.}, ``Sonar data simulation with application to multi-beam echo sounders,'' in \emph{4th Underwater Acoustics Conference and Exhibition (UACE)}, 2017. [Online]. Available: \url{https://www.uaconferences.org/docs/UACE2017_Papers/265_UACE2017.pdf}
\BIBentrySTDinterwordspacing

\bibitem{porter1987}
M.~B. Porter and H.~P. Bucker, ``Gaussian beam tracing for computing ocean acoustic fields,'' \emph{Journal of the Acoustical Society of America}, vol.~82, pp. 1349--1359, 1987.

\bibitem{porter2011}
\BIBentryALTinterwordspacing
M.~B. Porter, ``The {BELLHOP} manual and user's guide,'' Heat, Light, and Sound Research, Tech. Rep. HLS-2010-1, 2011, preliminary draft. [Online]. Available: \url{https://oalib-acoustics.org/website_resources/Rays/HLS-2010-1.pdf}
\BIBentrySTDinterwordspacing

\bibitem{voronovich1985}
\BIBentryALTinterwordspacing
A.~G. Voronovich, ``Small-slope approximation in wave scattering by rough surfaces,'' \emph{Soviet Physics JETP}, vol.~62, pp. 65--70, 1985. [Online]. Available: \url{https://www.jetp.ras.ru/cgi-bin/dn/e_062_01_0065.pdf}
\BIBentrySTDinterwordspacing

\bibitem{thorsos1995}
E.~I. Thorsos and S.~L. Broschat, ``An investigation of the small slope approximation for scattering from rough surfaces. {Part I}. theory,'' \emph{Journal of the Acoustical Society of America}, vol.~97, pp. 2082--2093, 1995.

\bibitem{jackson1998}
D.~R. Jackson and A.~N. Ivakin, ``Scattering from elastic sea beds: First-order theory,'' \emph{Journal of the Acoustical Society of America}, vol. 103, pp. 336--345, 1998.

\bibitem{knott1899}
C.~G. Knott, ``Reflexion and refraction of elastic waves, with seismological applications,'' \emph{Philosophical Magazine}, vol.~48, pp. 64--97, 1899.

\bibitem{lamb1917}
H.~Lamb, ``On waves in an elastic plate,'' \emph{Proceedings of the Royal Society A}, vol.~93, pp. 114--128, 1917.

\bibitem{fiorito1979}
R.~Fiorito, W.~Madigosky, and H.~\"Uberall, ``Resonance theory of acoustic waves interacting with an elastic plate,'' \emph{Journal of the Acoustical Society of America}, vol.~66, pp. 1857--1866, 1979.

\bibitem{eckart1953}
C.~Eckart, ``The scattering of sound from the sea surface,'' \emph{Journal of the Acoustical Society of America}, vol.~25, pp. 566--570, 1953.

\bibitem{fisher1953}
R.~A. Fisher, ``Dispersion on a sphere,'' \emph{Proceedings of the Royal Society A}, vol. 217, pp. 295--305, 1953.

\bibitem{thorsos1988}
E.~I. Thorsos, ``The validity of the {Kirchhoff} approximation for rough surface scattering using a {Gaussian} roughness spectrum,'' \emph{Journal of the Acoustical Society of America}, vol.~83, pp. 78--92, 1988.

\bibitem{shinozuka1972}
M.~Shinozuka and C.-M. Jan, ``Digital simulation of random processes and its applications,'' \emph{Journal of Sound and Vibration}, vol.~25, pp. 111--128, 1972.

\bibitem{box1958}
G.~E.~P. Box and M.~E. Muller, ``A note on the generation of random normal deviates,'' \emph{Annals of Mathematical Statistics}, vol.~29, pp. 610--611, 1958.

\bibitem{mccullagh1996}
P.~McCullagh, ``M\"obius transformation and {Cauchy} parameter estimation,'' \emph{Annals of Statistics}, vol.~24, pp. 787--808, 1996.

\bibitem{kajiya1986}
J.~T. Kajiya, ``The rendering equation,'' \emph{Computer Graphics}, vol.~20, no.~4, pp. 143--150, 1986.

\bibitem{veach1995}
\BIBentryALTinterwordspacing
E.~Veach and L.~J. Guibas, ``Optimally combining sampling techniques for {Monte Carlo} rendering,'' in \emph{Proceedings of SIGGRAPH}, 1995, pp. 419--428. [Online]. Available: \url{https://graphics.stanford.edu/papers/combine/}
\BIBentrySTDinterwordspacing

\bibitem{jiang2010}
Y.~Jiang and W.~Xu, ``Near-field beamforming for a multi-beam echo sounder: Approximation and error analysis,'' in \emph{OCEANS 2010 IEEE Sydney}, 2010.

\bibitem{kaiser1980}
J.~F. Kaiser and R.~W. Schafer, ``On the use of the {$I_0$-sinh} window for spectrum analysis,'' \emph{IEEE Transactions on Acoustics, Speech, and Signal Processing}, vol.~28, pp. 105--107, 1980.

\bibitem{whittaker1915}
E.~T. Whittaker, ``On the functions which are represented by the expansions of the interpolation-theory,'' \emph{Proceedings of the Royal Society of Edinburgh}, vol.~35, pp. 181--194, 1915.

\bibitem{laakso1996}
T.~I. Laakso, V.~V\"alim\"aki, M.~Karjalainen, and U.~K. Laine, ``Splitting the unit delay: Tools for fractional delay filter design,'' \emph{IEEE Signal Processing Magazine}, vol.~13, pp. 30--60, 1996.

\bibitem{parker2010}
S.~G. Parker \emph{et~al.}, ``{OptiX}: A general purpose ray tracing engine,'' \emph{ACM Transactions on Graphics}, vol.~29, no.~4, p.~66, 2010.

\bibitem{sobol1967}
I.~M. Sobol', ``On the distribution of points in a cube and the approximate evaluation of integrals,'' \emph{USSR Computational Mathematics and Mathematical Physics}, vol.~7, no.~4, pp. 86--112, 1967.

\bibitem{salmon2011}
J.~K. Salmon, M.~A. Moraes, R.~O. Dror, and D.~E. Shaw, ``Parallel random numbers: As easy as 1, 2, 3,'' in \emph{Proceedings of SC '11}, 2011.

\bibitem{neal2015}
\BIBentryALTinterwordspacing
R.~M. Neal, ``Fast exact summation using small and large superaccumulators,'' 2015. [Online]. Available: \url{https://arxiv.org/abs/1505.05571}
\BIBentrySTDinterwordspacing

\bibitem{gerstner1809}
F.~Gerstner, ``Theorie der {Wellen},'' \emph{Annalen der Physik}, vol.~32, pp. 412--445, 1809.

\bibitem{mackenzie1981}
K.~V. Mackenzie, ``Nine-term equation for sound speed in the oceans,'' \emph{Journal of the Acoustical Society of America}, vol.~70, pp. 807--812, 1981.

\bibitem{masetti2020}
G.~Masetti, M.~J. Smith, L.~A. Mayer, and J.~G.~W. Kelley, ``Applications of the {Gulf of Maine} operational forecast system to enhance spatio-temporal oceanographic awareness for ocean mapping,'' \emph{Frontiers in Marine Science}, vol.~6, p. 804, 2020.

\bibitem{rodrigues1840}
\BIBentryALTinterwordspacing
O.~Rodrigues, ``Des lois g\'eom\'etriques qui r\'egissent les d\'eplacements d'un syst\`eme solide dans l'espace, et de la variation des coordonn\'ees provenant de ces d\'eplacements consid\'er\'es ind\'ependamment des causes qui peuvent les produire,'' \emph{Journal de Math\'ematiques Pures et Appliqu\'ees}, vol.~5, pp. 380--440, 1840. [Online]. Available: \url{https://www.numdam.org/item/JMPA_1840_1_5__380_0/}
\BIBentrySTDinterwordspacing

\bibitem{ocheltree1989}
K.~B. Ocheltree and L.~A. Frizzell, ``Sound field calculation for rectangular sources,'' \emph{IEEE Transactions on Ultrasonics, Ferroelectrics, and Frequency Control}, vol.~36, pp. 242--248, 1989.

\bibitem{francois1}
R.~E. Francois and G.~R. Garrison, ``Sound absorption based on ocean measurements. {Part I}. {Pure} water and magnesium sulfate contributions,'' \emph{Journal of the Acoustical Society of America}, vol.~72, pp. 896--907, 1982.

\bibitem{francois2}
------, ``Sound absorption based on ocean measurements. {Part II}. {Boric} acid contribution and equation for total absorption,'' \emph{Journal of the Acoustical Society of America}, vol.~72, pp. 1879--1890, 1982.

\bibitem{millero1981}
F.~J. Millero and A.~Poisson, ``International one-atmosphere equation of state of seawater,'' \emph{Deep Sea Research Part A. Oceanographic Research Papers}, vol.~28, pp. 625--629, 1981.

\bibitem{sharqawy2010}
M.~H. Sharqawy, J.~H. Lienhard~V, and S.~M. Zubair, ``Thermophysical properties of seawater: a review of existing correlations and data,'' \emph{Desalination and Water Treatment}, vol.~16, pp. 354--380, 2010.

\bibitem{thorne2008}
P.~D. Thorne and R.~Meral, ``Formulations for the scattering properties of suspended sandy sediments for use in the application of acoustics to sediment transport processes,'' \emph{Continental Shelf Research}, vol.~28, pp. 309--317, 2008.

\bibitem{urick1948}
R.~J. Urick, ``The absorption of sound in suspensions of irregular particles,'' \emph{Journal of the Acoustical Society of America}, vol.~20, pp. 283--289, 1948.

\bibitem{minnaert1933}
M.~Minnaert, ``On musical air-bubbles and the sounds of running water,'' \emph{Philosophical Magazine}, vol.~16, pp. 235--248, 1933.

\bibitem{prosperetti1977}
A.~Prosperetti, ``Thermal effects and damping mechanisms in the forced radial oscillations of gas bubbles in liquids,'' \emph{Journal of the Acoustical Society of America}, vol.~61, pp. 17--27, 1977.

\bibitem{commander1989}
K.~W. Commander and A.~Prosperetti, ``Linear pressure waves in bubbly liquids: Comparison between theory and experiments,'' \emph{Journal of the Acoustical Society of America}, vol.~85, pp. 732--746, 1989.

\bibitem{jech2015}
J.~M. Jech \emph{et~al.}, ``Comparisons among ten models of acoustic backscattering used in aquatic ecosystem research,'' \emph{Journal of the Acoustical Society of America}, vol. 138, pp. 3742--3764, 2015.

\bibitem{foldy1945}
L.~L. Foldy, ``The multiple scattering of waves. {I}. {General} theory of isotropic scattering by randomly distributed scatterers,'' \emph{Physical Review}, vol.~67, pp. 107--119, 1945.

\bibitem{rapp1991}
\BIBentryALTinterwordspacing
C.~Rapp, ``Effects of {HPA}-nonlinearity on a {4-DPSK/OFDM}-signal for a digital sound broadcasting system,'' in \emph{Second European Conference on Satellite Communications}, ser. ESA SP-332, 1991, pp. 179--184. [Online]. Available: \url{https://elib.dlr.de/33776/}
\BIBentrySTDinterwordspacing

\bibitem{giannoulis2012}
\BIBentryALTinterwordspacing
D.~Giannoulis, M.~Massberg, and J.~D. Reiss, ``Digital dynamic range compressor design: A tutorial and analysis,'' \emph{Journal of the Audio Engineering Society}, vol.~60, pp. 399--408, 2012. [Online]. Available: \url{https://aes.org/publications/elibrary-page/?id=16354}
\BIBentrySTDinterwordspacing

\bibitem{foote2005}
K.~G. Foote \emph{et~al.}, ``Protocols for calibrating multibeam sonar,'' \emph{Journal of the Acoustical Society of America}, vol. 117, pp. 2013--2027, 2005.

\end{thebibliography}

\clearpage
\appendix
\numberwithin{figure}{section}
\numberwithin{table}{section}
\renewcommand{\theHfigure}{\thesection.\arabic{figure}}
\renewcommand{\theHtable}{\thesection.\arabic{table}}
\section{Free-Surface Geometry, Stratified Propagation, and Bulk Absorption}\label{app:prop}
Optional environmental, kinematic, and medium modules plug into Stages~2 and~4 without altering the surface scattering operator.

\paragraph{Free-surface mesh and sound-speed tracing.}
Water surfaces follow a supplied height field or five Gerstner wave components~\cite{gerstner1809} controlling geometric visibility only (micro-roughness enters via Section~\ref{sec:scatter}). Reference sound speed \(c_0\) equals the mean of retained depth-profile knots (falling back to Mackenzie's nine-term seawater equation~\cite{mackenzie1981} at 5~m depth when missing; freshwater tanks should supply speeds explicitly). For piecewise-linear \(c(z)\) with vertical-plane tangent \((h,v)=(\cos\gamma,\sin\gamma)\), constant-gradient layer tracing~\cite{masetti2020} preserves horizontal slowness:
\begin{equation}
 \frac{h}{c(z)}=\mathrm{constant},\qquad
 \frac{d\gamma}{ds}=-\frac{h}{c(z)}\frac{dc}{dz},\qquad
 \tau=\int_{\mathcal P}\frac{ds}{c(z)}.
\end{equation}
Layer arcs are split at knots and turning points using midpoint slowness without nudging endpoints. Prescribed connections iteratively match launch angle to the chord miss tolerance and replay occlusion checks.

\begin{figure}[!htb]
\centering\includegraphics[width=\linewidth]{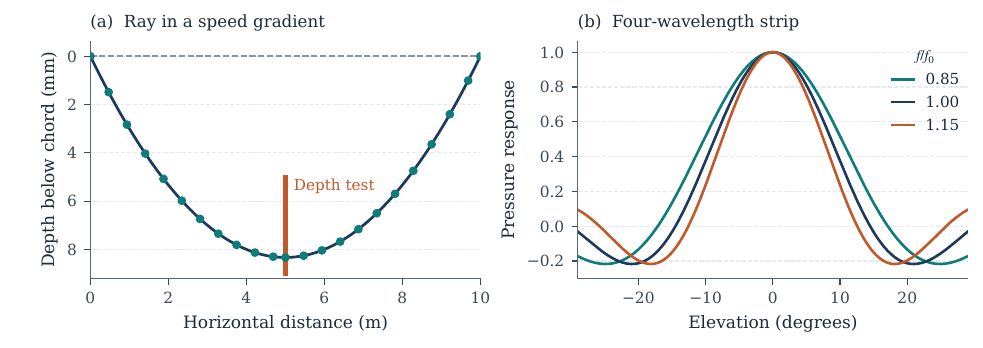}
\caption{Directional propagation effects. (a) Sampled vertices along a 10~m ray in a linear speed gradient (vertical sag in mm; red line marks the numerical occlusion test). (b) Signed pressure pattern of a uniform vertical strip of height \(4c_0/f_0\) at three frequency ratios.}\label{fig:rays}
\end{figure}

\paragraph{Moving-receiver kinematics and elevation pattern.}
For a receiver translating at \(\vec v\) after outbound time \(\tau_o\) to \(\vec x\), total delay iterates \(T_{n+1}=\tau_o+\tau(\vec x,\vec x_{\mathrm{tx}}+\vec v T_n)\) (up to 16 steps, \(10^{-11}\)~s tolerance). Under angular velocity \(\vec\omega\), arrivals rotate into the launch sensor frame and then via Rodrigues' formula~\cite{rodrigues1840} by \(-T\vec\omega\) whenever \(\|\vec\omega\|T>10^{-6}\)~rad (intra-pulse Doppler shifts omitted). A rectangular radiator of vertical height \(H\) steered to \(\epsilon_s\)~\cite{ocheltree1989} contributes signed elevation factor
\begin{equation}
 E_f(\epsilon)=\operatorname{sinc}\!\left[\frac{fH}{c_0}(\sin\epsilon-\sin\epsilon_s)\right],\qquad \operatorname{sinc}(u)=\frac{\sin(\pi u)}{\pi u},
\end{equation}
applied on both transmit and receive tangents (Figure~\ref{fig:rays}).

\paragraph{Bulk absorption and checks.}
Seawater absorption \(a_w\) (dB/m) combines Francois--Garrison pure-water, magnesium-sulfate, and boric-acid terms~\cite{francois1,francois2} (extrapolated above 1~MHz when used at 1.2/2.1~MHz), scaling path pressure by \(10^{-a_w L/20}\); crossing suspended-volume packets \(p\) applies \(T_f^{\mathrm{vol}}=\exp[\sum_p(-\alpha_{pf}+i\Delta k_{pf})s_p]\). On a 1~m vertical gradient (1500--1501~m/s), round-trip time matches exact \(2\ln(1501/1500)\)~s to \(-0.0373^\circ\) at 2.1~MHz; in Figure~\ref{fig:rays}a, max sag is 8.333325 vs.\ 8.333310~mm; a receiver approaching at 30~m/s from 10~m matches \(20/1530\)~s within \(1.75\times10^{-10}\)~s.

\section{Dilute Particle and Gas-Bubble Volume Scattering}\label{app:volume}
Volume packets specify radius-bin number densities \(n_l\) (\(\mathrm{m}^{-3}\)) constrained to match gas or sediment volume fraction. Seawater density follows Millero--Poisson~\cite{millero1981} and dynamic viscosity follows Sharqawy et al.~\cite{sharqawy2010}. Quartz sand uses Thorne--Meral empirical scattering~\cite{thorne2008} plus Urick viscous-slip absorption~\cite{urick1948} for \(ka_l\le0.3\). Gas bubbles capture Minnaert resonance~\cite{minnaert1933} via Commander--Prosperetti's damped oscillator~\cite{prosperetti1977,commander1989} for \(a_l<50\,\mu\mathrm{m},ka_l<0.3\), transitioning to pressure-release sphere partial waves \(-j_n(ka_l)/h_n^{(1)}(ka_l)\)~\cite{jech2015} at larger radii. Foldy's independent-scatterer model~\cite{foldy1945} gives \(Q=4\pi\sum_l n_l F_l\) and effective wavenumber shift \(Q/(\sqrt{k^2+Q}+k)\); discrete sampling draws bin \(l\) with probability \(p_l=n_l/\sum_j n_j\) and scales field by \(1/\sqrt{p_l}\). Doubling density doubles \(s_v\) and attenuation/shift ratios to within \(10^{-5}\); stratified 100-draw tests recover cross-frequency second moments below \(10^{-13}\) relative error.

\section{Receiver Impairments and Optional Display Chain}\label{app:rx}
Array imperfections include per-element gain/phase offsets, quadratic phase error, and optional correlated delay screens (currently 160-element arrays). Electronic noise draws from independent Philox counters with optional range-axis correlation filtering. Above compression knee \(A_0>0\), Rapp's smooth saturation curve~\cite{rapp1991} scales each branch by \([1+(A/A_0)^4]^{-1/4}\). Optional 16-bit signed IQ quantization acts on the summed beam signal while keeping component planes unquantized. Display mapping applies range-dependent gain control and standard soft-knee dynamic-range compression~\cite{giannoulis2012} (4th-power cross-beam detector, 6~dB knee, 3:1 ratio). All IQ benchmarks run strictly upstream of display compression.

\section{Numerical Verification and Sub-Bin Diagnostics}\label{app:verif}
This appendix documents host-side mathematical checks (kernel \texttt{b08ba23}, GCC~13.3, C++20, \texttt{-O3}), Monte Carlo convergence, wide-angle SSA-1 comparison, and sub-bin finite-plate localization diagnostics.

\paragraph{Planar layer solver and local scattering identities.}
Across 14,400 cases (1 and 2~mm plates, air/water backing, two losses, five frequencies around 1.2/2.1~MHz, 180 angles \(0^\circ\text{--}89.5^\circ\)), the layer formula matches an independent six-equation solver to \(3.38\times10^{-13}\) maximum complex error. Adaptive tabulation error evaluated at \(10^5\) uniform midpoints is \(1.67\times10^{-6}\) (half-space, 1,826 intervals) and \(1.60\times10^{-6}\) (layer, 5,971 intervals). Table~\ref{tab:residuals} verifies the four local operator identities over 648 hemisphere integrations crossing fluid, elastic half-space, and air-backed layer interfaces at 1.2/2.1~MHz. In the alternative zero-short-length fluid branch, the kernel constructs \(z=\sqrt{D_0}+i\xi_1\sqrt{D_1}\) and adds \(i\xi_2\sqrt{D_2}\operatorname{ph}(z)\) in quadrature using fixed object-space signs \(\xi_1,\xi_2\in\{-1,1\}\), preserving local complex reciprocity.

\begin{table}[!htb]
\centering\small
\caption{Maximum absolute residuals for the local scattering operator (dimensionless for reflected fraction and coherent mean; \(\mathrm{sr}^{-1}\) for local power; \(\mathrm{sr}^{-1/2}\) for reciprocity).}\label{tab:residuals}
\smallskip
\begin{tabular*}{\linewidth}{@{\extracolsep{\fill}}llr@{}}
\toprule
Quantity & Comparison & Residual \\
\midrule
Reflected fraction & 648 hemisphere integrals vs.\ interpolated budget & \(6.78\times10^{-13}\) \\
Local power & Squared pressure vs.\ sum of three densities & \(4.55\times10^{-13}\) \\
Reciprocity & Complex endpoint exchange at fixed marks & \(2.99\times10^{-16}\) \\
Coherent mean & Six unit-power phase averages vs.\ \(a\) & \(4.80\times10^{-15}\) \\
\bottomrule
\end{tabular*}
\end{table}

\begin{figure}[!htb]
\centering\includegraphics[width=\linewidth]{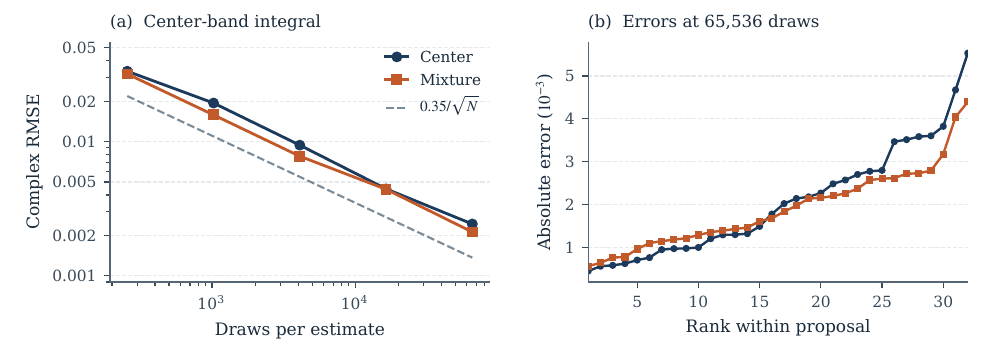}
\caption{Monte Carlo convergence on the fixed complex integral over 32 streams. (a) Complex RMSE versus draw count with \(0.35/\sqrt{N}\) reference slope. (b) Sorted absolute errors at 65,536 draws within each proposal.}\label{fig:conv}
\end{figure}

\paragraph{Path-sampling convergence.}
An analytical two-interaction test (12 combinations of launch count and proposal probability) recovers exact mean \(0.497720886i\) and variance \(0.00495936\). For the fixed-mark broadband integral \(I=\int_0^1\int_0^{2\pi}A_{f_0}(c,\phi)(0.6-0.4i)e^{2ic}\sqrt{c}\,d\phi\,dc\) (3.5~MRayl fluid, reference \(0.23767772+0.41515682i\)), 32 independent Philox streams converge at the expected \(N^{-1/2}\) rate (Figure~\ref{fig:conv}), with RMSE falling from 0.03347 (256 draws) to 0.002434 (65,536 draws) under center-band sampling and from 0.03195 to 0.002122 under equal-weight \(\{0.72,1.2,1.68\}\)~MHz mixture sampling.

\begin{figure}[!htb]
\centering\includegraphics[width=\linewidth]{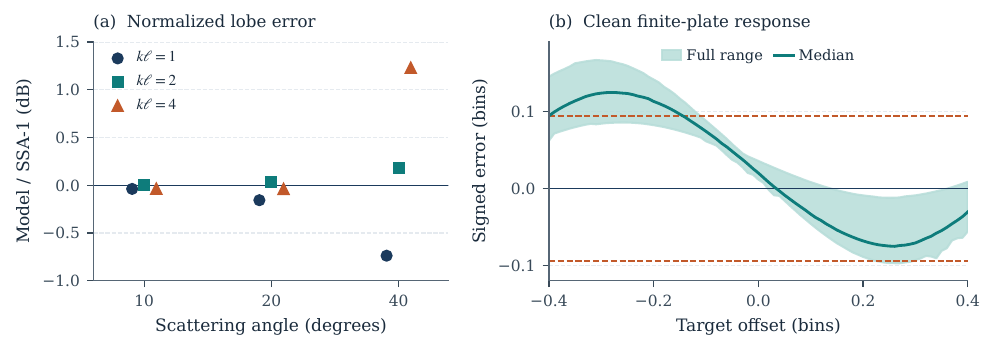}
\caption{Model diagnostic limits. (a) Signed power ratios relative to normalized SSA-1 across three correlation lengths at \(k\sigma=0.03\). (b) Median and full range of clean-IQ sub-bin range-centroid errors across 27 site--seed combinations per offset (dashed lines: \(\pm0.094\)-bin tolerance).}\label{fig:diagnostics}
\end{figure}

\paragraph{Wide-angle comparison with SSA-1.}
Comparing the normalized normal-incidence long-scale lobe against scalar first-order small-slope theory (SSA-1)~\cite{thorsos1995} at \(k\sigma=0.03\) and \(k\ell\in\{1,2,4\}\) (Figure~\ref{fig:diagnostics}a), discrepancies stay within 0.1559~dB at \(10^\circ\text{--}20^\circ\) and reach \(-0.7371\)~dB (\(k\ell=1\)) and \(+1.2302\)~dB (\(k\ell=4\)) at \(40^\circ\), because \(F_1(c^2)\to c^4\) scales the off-axis Gaussian exponent by \((1+c^2)/2\), broadening the angular tail while conserving total power.

\paragraph{Sub-bin range localization of a finite reflector.}
Across 2,187 synthetic placements of a \(2\times16\)~mm plate (rows 110, 206, 300; beams 32, 128, 223; 81 offsets in \([-0.40,+0.40]\) bins; 3 seeds), signed seven-bin centroid error \(e=(\sum_{j=-3}^3 jP_j/\sum_{j=-3}^3 P_j)-\delta\) shows a repeatable sub-bin bias even without noise (Tables~\ref{tab:centroids}--\ref{tab:paired}, Figure~\ref{fig:diagnostics}b), shifting from \(+0.1233\) bins at \(\delta=-0.25\) to \(+0.0200\) at \(0\) and \(-0.0749\) at \(+0.25\) due to finite extent, pulse deposition, fractional-delay filtering, and steering quantization. Paired noise differences grow with range-dependent SNR (only 6/2,187 pairs changed peak beam, all at row 206).

\begin{table}[!htb]
\centering\small
\caption{Absolute range-centroid errors (bins) across 2,187 finite-plate placements (0.094~bins = 0.27~mm).}\label{tab:centroids}
\smallskip
\begin{tabular*}{\linewidth}{@{\extracolsep{\fill}}lrrrr@{}}
\toprule
Signal condition & Median & 95th percentile & Maximum & Above 0.094 \\
\midrule
Clean IQ & 0.06975 & 0.15201 & 0.16675 & 664 / 2,187 \\
Noisy IQ & 0.06914 & 0.15157 & 0.17351 & 677 / 2,187 \\
\bottomrule
\end{tabular*}
\end{table}

\begin{table}[!htb]
\centering\small
\caption{Absolute paired centroid error changes \(|e_{\mathrm{noisy}}-e_{\mathrm{clean}}|\) (bins) per range row.}\label{tab:paired}
\smallskip
\begin{tabular*}{.93\linewidth}{@{\extracolsep{\fill}}lrrrr@{}}
\toprule
Range row & Pairs & Median & 95th percentile & Maximum\\
\midrule
110 & 729 & 0.00028 & 0.00114 & 0.00320\\
206 & 729 & 0.00111 & 0.00536 & 0.01297\\
300 & 729 & 0.00223 & 0.02092 & 0.06092\\
\bottomrule
\end{tabular*}
\end{table}

\end{document}